\pdfoutput=1
\documentclass[conference]{IEEEtran}
\usepackage{times}
\usepackage{latexsym}
\usepackage[T1]{fontenc}
\usepackage[utf8]{inputenc}
\usepackage{microtype}
\usepackage{graphicx}
\graphicspath{{./}{images/}}
\usepackage{booktabs}
\usepackage{amsmath}
\usepackage{amssymb}
\usepackage{multirow}
\usepackage{tikz}
\usetikzlibrary{arrows.meta, positioning, calc}

\usepackage[hidelinks]{hyperref}

\makeatletter
\def\ps@IEEEtitlepagestyle{%
  \def\@oddhead{\mbox{}\footnotesize
    \begin{tabular}[b]{@{}l@{}}
      2026 29th International Conference on Computer and Information Technology (ICCIT)\\
      18--20 December 2026, Cox's Bazar, Bangladesh
    \end{tabular}\hfil}%
  \def\@evenhead{\@oddhead}%
  \def\@oddfoot{\mbox{}\footnotesize 979-8-3195-0171-4/26/\$31.00~\copyright2026~IEEE\hfil}%
  \def\@evenfoot{\@oddfoot}%
}
\makeatother

\title{Modeling Temporal and Semantic Contradictions\\in Bangla YouTube Clickbait}

\author{%
\IEEEauthorblockN{Rafsan Kabir Taaseen$^{1}$, Mueej Al Basit$^{1}$, Mahfuz Kamal Sohan$^{1}$, Mehedi Ahamed$^{2,*}$}
\IEEEauthorblockA{$^{1}$Islamic University of Technology, Board Bazar, Gazipur-1704, Bangladesh\\
$^{2}$Southeast University, 251/A \& 252 Tejgaon Industrial Area, Dhaka-1208, Bangladesh\\
Email: \{rafsankabir, mueejalbasit, mahfuzkamal\}@iut-dhaka.edu, mehedi.ahamed@seu.edu.bd}
}
\begin{document}
\maketitle
\begin{abstract}
Clickbait detection is well studied for text headlines and, more recently, for static thumbnail-article pairs. Yet no earlier work asks whether a video's own progression over time gives away a lie, and no one has directly weighed a visual-timeline signal against a speech-based one for a low-resource language. We close this gap with two matched-architecture systems for Bangla YouTube clickbait detection. \textbf{VTCF} pairs a title encoder (BanglaBERT) with a Vision Transformer that reads three frames sampled over time - hook, context, and delivery - fusing them through cross-modal attention and training in part on a new \textbf{Temporal Divergence Score (TDS)} that captures how much the hook and delivery frames differ. \textbf{SemanticVTCF}, on the other hand, compares the title against an LLM-generated summary of the full spoken transcript, guided by an analogous \textbf{Semantic Divergence Score (SDS)}. The results make a clear case for looking at video, not just text: VTCF reaches \textbf{F1\,=\,0.9963} on our held-out test set, matching a vision-only version and comfortably beating a text-only baseline (F1\,=\,0.9851). The gap widens on a small, deliberately hard subset of videos where the text-only model is confidently wrong, VTCF recovers \textbf{100\%} of the cases it can evaluate, while SemanticVTCF manages only \textbf{64\%}. A manual read of the failures traces this gap to one root cause: LLM summarization flattens speech into a neutral register, washing out exactly the production-style cues, banners, B-roll editing, channel branding, that visual modeling picks up on directly. This paper presents a comprehensive verification pass, including leakage screening, an isolated title-only control, and manual inspection of model inputs. The code is available at: \url{https://github.com/KraKEn-bit/Multi-Modal-Clickbait-Analysis}.

\end{abstract}

\vspace*{-0.8em}
\section{Introduction}
\vspace*{-0.5em}

Clickbait, a headline or thumbnail that misrepresents what a video actually contains, purely to earn a click, is a well-studied problem for text \cite{chakraborty2016stop, biyani2016amazing, anand2017neural, rony2017diving} and, increasingly, for static image-text pairs \cite{yu-etal-2024-multimodal, islam2026ytclickbait21k}. Yet every existing multimodal approach still treats a video's visual signal as a single static artifact, a thumbnail, rather than as something that unfolds over time with its own narrative arc. Audio transcripts have appeared as one signal among several in ensemble detectors \cite{gamage2021baitradar}, but no prior work builds a dedicated architecture that puts a title's \emph{promise} directly against the \emph{delivery} encoded in a video's own visual timeline or its spoken content, and no one has asked which of these two signals actually holds up on the hardest, most deceptive cases. This gap for Bangla was taken, using BaitBuster-Bangla \cite{imran2024baitbuster}, the largest available clickbait corpus for the language. We introduce \textbf{VTCF}, which samples three frames per video (hook, context, delivery) and detects title-video contradiction via cross-modal attention and a novel TDS metric, trained with a contrastive loss adapted from prior work (Eq.~\ref{eq:tds}--\ref{eq:total}). Alongside it, \textbf{SemanticVTCF} contrasts the title against an LLM-summarized transcript instead, adapting the same divergence objective to speech through an analogous Semantic Divergence Score (Eq.~\ref{eq:sds}).

Head-to-head on identical hard cases, visual contradiction wins clearly: it rescues \textbf{100\%} of cases where text alone fails, versus \textbf{64\%} for the semantic axis, and we back this with a mechanistic explanation and a statistical audit, not just the raw numbers. We also document, transparently and in table form, the engineering failures along the way (mislabelled-language ASR, a leaky text-only baseline, split drift, a checkpoint-format mismatch) as a reproducibility contribution of its own. Finally, a counterintuitive finding occurs two times: in both cases the level of TDS and semantic divergence are \emph{lower} for clickbait than for genuine videos, the very thing that contradicts the prediction of the classical bait-and-switch hypothesis.

\vspace{-0.62em}

\section{Related Work}
\vspace*{-0.5em}

\paragraph{Text-only detection} content is well developed in English \cite{potthast-etal-2018-crowdsourcing}, Turkish \cite{genc2023clickbaittr}, and Romanian \cite{broscoteanu-ionescu-2023-rociclo}, with high F1 scores being achieved based just on headlines.

\paragraph{Static multimodal approaches} pair one thumbnail with linked text. Yu et al.\ \cite{yu-etal-2024-multimodal} separate invariant, scenario-specific, and noise factors across thumbnail-headline-article triples but don't extend to video. YTClickbait21K \cite{islam2026ytclickbait21k} scores textual, visual, and cross-modal consistency from thumbnails and metadata instead. Neither treats a video as a timeline.

\paragraph{Audio/transcript signals} appear only as one input among many, as in BaitRadar \cite{gamage2021baitradar} and cognitive-evidence work \cite{varshney2021cognitive}. None builds a dedicated promise-delivery model around speech, and none works in Bangla.

\paragraph{Contrastive title-content divergence.} Broscoțeanu and Ionescu \cite{broscoteanu-ionescu-2023-rociclo, cult1k, squeeze} use a margin-based cosine-dissimilarity contrastive loss over title and article-body embeddings, in the metric-learning tradition \cite{hadsell2006dimensionality, schroff2015facenet, oord2018representation}. We carry this loss family into two new settings: intra-video frames and speech summaries- adding two modalities and a low-resource language at once (Section~\ref{sec:formula-adapt} details what we adapt).

No prior work treats a video's visual arc as a contradiction signal, builds a speech-based promise-delivery model for a low-resource language, \emph{and} compares both axes under matched hard-case conditions like ours.

\vspace*{-0.6 em}
\section{Dataset}
\label{sec:data}
\vspace*{-0.5em}

We build both systems on BaitBuster-Bangla \cite{imran2024baitbuster} (253{,}070 entries, 58 channels), restricting every experiment to its 10{,}000 human-annotated (Clickbait/Not) entries so both findings are anchored to the same human-produced labels, rather than a noisier automatic one, letting us compare the two axes fairly.
Both pipelines (Figs.~\ref{fig:architecture} and~\ref{fig:architecture-semantic}) start from the same 10{,}000-video annotated pool and the same 8{,}054 live videos. VTCF uses an 80/10/10 train/val/test split (6{,}437/805/805); SemanticVTCF uses the same ratio on its usable subset (1{,}272/159/160). The hard-case set is a separate collection of 33 videos (29 evaluable for VTCF; 25 for SemanticVTCF), not a train/val/test partition of those sizes. Both final splits are seeded once and persisted to a fixed file, rather than recomputed per run, so their composition cannot silently drift as the corpus changes (Section~\ref{sec:verification}).
\paragraph{VTCF corpus.} For each surviving video we extract three keyframes, hook (opening), context (midpoint), delivery (closing), via PySceneDetect's content-aware scene-boundary detector \cite{castellano2020pyscenedetect} at its standard sensitivity, resizing each to $224{\times}224$. The hook and delivery frames are the first and last detected shot; the context frame is the shot nearest the temporal midpoint, so the three samples always span the full hook-to-delivery arc rather than clustering in one segment.
\paragraph{SemanticVTCF corpus.} Per-video ASR plus LLM summarization is the bottleneck of the whole pipeline, so its cost at scale limits us to a stratified 20\% subset rather than the full 8{,}047 videos (Limitations, Section~\ref{sec:limitations}); scaling up was judged not worth the extra time for what was designed as our second, exploratory axis. For each video we extract audio with \texttt{ffmpeg}, isolate speech with Silero VAD, transcribe it with a Bengali-fine-tuned Whisper model \cite{radford2023whisper}, summarize the transcript with Gemini \cite{team2024gemini}, and separately extract thumbnail text with EasyOCR~\cite{shi2017end}, few-shot OCR ~\cite{fewshotocr} under confidence filtering (Section~\ref{sec:ocr}).
\paragraph{ASR model selection.} Because Bangla ASR is under-resourced, we benchmarked three candidates on an identical 50-video pilot: a generic multilingual Whisper checkpoint, IndicWav2Vec, and a Bengali-fine-tuned Whisper checkpoint. The first two produced degenerate or wrong-language output, in several cases transcribing Bangla speech as if it were Hindi, unusable as summarizer input regardless of prompt. Only the Bengali-fine-tuned checkpoint produced readable transcripts across all 50 pilot videos (\textbf{50/50} versus 0/50), and was chosen as the production ASR backbone.
\paragraph{Hard subset.} Our general test set is almost entirely solvable from the title alone (Section~\ref{sec:verification}), so it cannot tell us whether video or speech adds anything beyond the title. To get a fair answer we build a hard-case set of 33 videos where a standalone text-only BanglaBERT baseline fails with confidence $>0.85$, convincing but misleading titles that fool a text-only reader with near-certainty, so any correction on this set can only come from the added modality. Coverage drops to 29 for VTCF (4 videos lack extractable frames) and 25 for SemanticVTCF (6 lack usable speech audio, 2 blocked by YouTube's bot detection).

\vspace*{-0.6em}
\section{Methodology}
\vspace*{-0.5em}

\begin{figure*}[t]
\centering
\includegraphics[width=0.85\textwidth, height=0.45\textwidth, keepaspectratio]{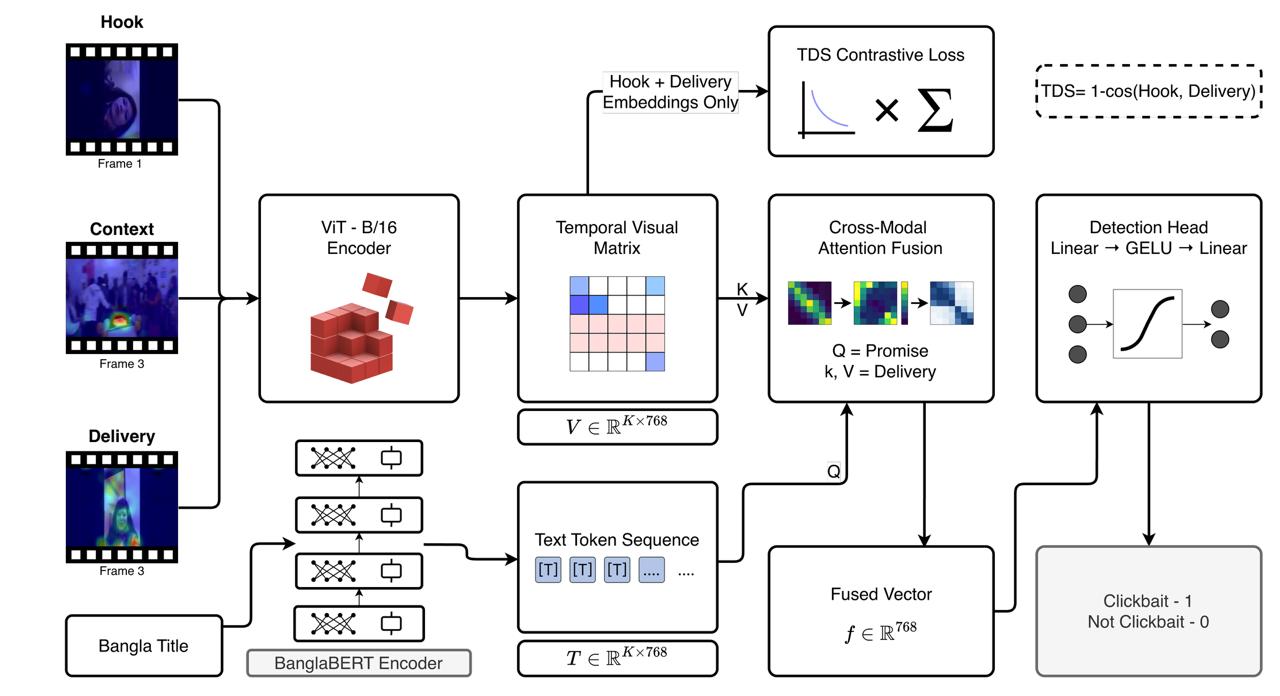}
\caption{VTCF architecture.}
\label{fig:architecture}
\end{figure*}
\begin{figure*}[t]
\centering
\includegraphics[width=0.77\textwidth, height=0.4\textwidth]{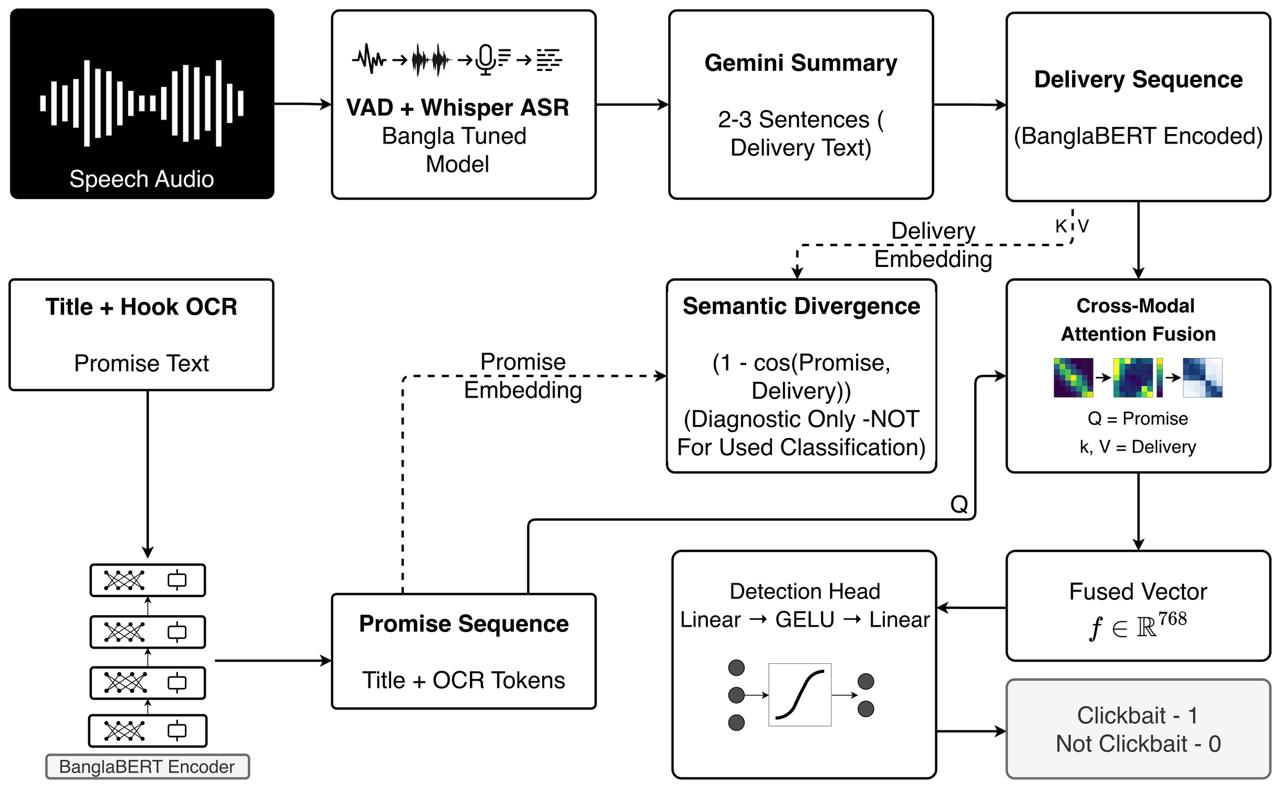}
\caption{SemanticVTCF architecture.}
\label{fig:architecture-semantic}
\end{figure*}

In Fig.\ref{fig:architecture}, VTCF architecture, the title (the ``promise'' sequence) attends over the three temporally sampled frames (the ``delivery'' sequence). In Fig.\ref{fig:architecture-semantic}, SemanticVTCF, the title, optionally with thumbnail OCR, plays the same promise role, but now queries a Gemini-generated transcript summary as the delivery sequence, through the same fusion module. In both figures, the dashed box marks a diagnostic-only signal (TDS or SDS) that is not itself used as the final classifier. The two architectures share one cross-attention fusion template~\cite{radford2021clip} and differ only in what counts as the ``delivery'' side, so we can attribute any performance difference to the evidence modality rather than to an architectural asymmetry between the two models.
\vspace*{-0.4em}
\subsection{VTCF (Visual-Temporal Contradiction Framework)}
\vspace*{-0.2em}
BanglaBERT \cite{bhattacharjee2022banglabert, devlin2019bert} encodes the title into $T\in\mathbb{R}^{L\times768}$. Each of the $K{=}3$ frames passes independently through ViT-B/16 \cite{dosovitskiy2021vit, vaswani2017attention}; the resulting [CLS] tokens stack into a temporal visual matrix $V\in\mathbb{R}^{K\times768}$. A learned temporal position embedding $P\in\mathbb{R}^{K\times768}$, one row per keyframe role, is added to $V$ before fusion, so the model can tell the hook frame apart from the delivery frame independent of what the frame shows. Cross-modal fusion uses multi-head attention with text as the query and position-tagged vision as the key/value: queries, keys, and values come from learned projections $W_Q, W_K, W_V \in \mathbb{R}^{768 \times 64}$, one triple per head, over $h{=}12$ heads (matching both backbones' 768-dimensional, 12-head configuration). Per-head attention is
$\mathrm{Attn}_i(TW_Q^i, (V{+}P)W_K^i, (V{+}P)W_V^i) = \mathrm{softmax}\!\big(\tfrac{TW_Q^i (\,(V{+}P)W_K^i)^\top}{\sqrt{64}}\big)(V{+}P)W_V^i$
The $h$ heads are concatenated, projected back to $\mathbb{R}^{768}$, and mean-pooled over the sequence to give $f\in\mathbb{R}^{768}$, which is passed to a two-layer MLP detection head.
\paragraph{Temporal Divergence Score (TDS).} Our central formula contribution measures how much a video's visuals shift from hook to delivery:
\vspace*{-0.5em}
\begin{equation}
\label{eq:tds}
\mathrm{TDS} = 1 - \cos(v_{\mathrm{hook}}, v_{\mathrm{delivery}})
\vspace*{-0.3em}
\end{equation}

computed directly from the ViT [CLS] embeddings. TDS plays two roles at once: it is a supervised contrastive training signal, and it is also a post-hoc, human-readable diagnostic attached to every prediction.
\vspace*{-0.9em}
\subsection{Adapting the Contrastive Divergence Loss}
\label{sec:formula-adapt}
\vspace*{-0.2em}
Broscoțeanu and Ionescu \cite{broscoteanu-ionescu-2023-rociclo} train on a generic margin-based cosine-dissimilarity contrastive loss over a promise embedding $p$ and a delivery embedding $d$:
\vspace*{-0.8em}
\begin{align*}
\mathcal{L}(p,d) = {}& y(1{-}\cos(p,d)) \\
&+ (1{-}y)\max\big(0, m{-}(1{-}\cos(p,d))\big)
\end{align*}
\vspace*{-0.2em}
with $y{=}1$ for clickbait and $y{=}0$ for genuine. We instantiate this same loss family \emph{twice}. For VTCF, $(p,d){=}(v_{\mathrm{hook}}, v_{\mathrm{delivery}})$, which gives the TDS loss
\begin{equation}
\label{eq:tds-loss}
\mathcal{L}_{\mathrm{TDS}} = y\cdot\mathrm{TDS} + (1{-}y)\max(0, m{-}\mathrm{TDS})
\end{equation}
and for SemanticVTCF, $(p,d)$ are the pooled promise (title\,+\,OCR) and delivery (summary) embeddings, giving an identically-shaped Semantic Divergence Score:
\begin{equation}
\label{eq:sds}
\mathrm{SDS} = 1-\cos(e_{\mathrm{promise}}, e_{\mathrm{delivery}}), \quad \mathcal{L}_{\mathrm{SDS}} \text{ as Eq.~\ref{eq:tds-loss}}
\end{equation}
with margin $m{=}0.5$ in both cases. Combined with class-weighted cross-entropy $\mathcal{L}_{\mathrm{det}}$, the full objective is
\begin{equation}
\label{eq:total}
\mathcal{L} = \alpha\,\mathcal{L}_{\mathrm{det}} + \beta\,\mathcal{L}_{\mathrm{div}}, \ \ \alpha{=}1.0,\ \beta{=}0.3
\end{equation}
with $\beta$ chosen via a validation-set sweep over $\{0.1,0.3,0.5,1.0\}$, trading off classification accuracy against a stable, well-separated divergence distribution. We want to emphasize that this is an explicit modality/language \emph{adaptation} of an existing loss, not a new loss formulation (see Limitations).
\paragraph{Why the margin stabilizes training.} The genuine-video term $(1{-}y)\max(0, m{-}(1{-}\cos(p,d)))$ has zero gradient whenever $1{-}\cos(p,d) \geq m$, that is, whenever a genuine pair is already at least $m$ apart in cosine distance. Only genuine pairs still closer than $m$ contribute a pull-apart gradient, with magnitude proportional to $m - (1{-}\cos(p,d))$. This is exactly what keeps training stable at $m{=}0.5$: without a margin, the loss would keep pushing every genuine pair toward maximal divergence ($1{-}\cos \to 2$), collapsing the embedding space into two extremes and destabilizing the shared detection head. The margin instead only asks genuine pairs to clear a fixed, modest separation threshold and then stops penalizing them, while clickbait pairs ($y{=}1$) always receive a gradient pulling them toward zero divergence regardless of the margin. Our validation sweep over $\beta$ (not $m$) confirmed that this fixed margin, rather than a smaller or larger one, gave the best-separated, most stable divergence distribution, at the chosen $\beta{=}0.3$.
\subsection{SemanticVTCF}
\vspace*{-0.2em}
Structurally parallel to VTCF (Figure~\ref{fig:architecture-semantic}): a shared BanglaBERT encoder embeds the title, the thumbnail OCR text, and the Gemini-generated transcript summary. Title text (plus OCR, gated by a confidence/script-ratio quality filter) forms the promise sequence (the query); the summary forms the delivery sequence (key/value) in the same fusion module used by VTCF. We train four ablations that mask unused streams only at the data level, so that any performance difference reflects information content rather than model capacity: title only, title plus OCR, title plus summary, and the full title+OCR+summary model, which we refer to as \textbf{A}, \textbf{B}, \textbf{C}, and \textbf{D} respectively for the rest of the paper.

\subsection{Training Configuration}
\vspace*{-0.2em}

We use AdamW with cosine decay and 10\% warmup, effective batch size 64 (via gradient accumulation), class-weighted cross-entropy, divergence weight $\beta{=}0.3$ (swept over $\{0.1,0.3,0.5,1.0\}$), and margin $m{=}0.5$. Training is two-phase: the fusion/detection head trains alone for two epochs with both backbones frozen, then everything is jointly fine-tuned at \textbf{1e-5} (backbones) and \textbf{2e-5} (fusion head). The lower backbone rate protects BanglaBERT/ViT's pretrained knowledge while the new head catches up. Class weighting corrects for the mild imbalance in the SemanticVTCF split (779 vs.\ 810).

\vspace*{-0.6 em}
\section{Result Analysis}
\label{sec:results}
\vspace*{-0.5em}

\subsection{VTCF: general test set and hard subset}
\begin{table}[t]
\centering
\footnotesize
\caption{VTCF and SemanticVTCF results, general and hard splits.}
\label{tab:vtcf-main}
\begin{tabular}{@{}llcc@{}}
\toprule
\textbf{Model} & \textbf{Split} ($n$) & \textbf{F1} & \textbf{Acc.} \\
\midrule
\multicolumn{4}{@{}l}{\emph{VTCF}} \\
Text-Only (title) & General (805) & 0.9851 & - \\
Vision-Only (frames) & General (805) & 0.9963 & - \\
\textbf{Full VTCF} & General (805) & \textbf{0.9963} & - \\
Text-Only & Hard (33) & 0.0000 & - \\
\textbf{Full VTCF} & Hard (29) & \textbf{1.0000} & - \\
\midrule
\multicolumn{4}{@{}l}{\emph{SemanticVTCF (ablations A--D)}} \\
A - title only & General (160) & 0.9937 & 0.9938 \\
B - title+OCR & General (160) & 1.0000 & 1.0000 \\
C - title+summary & General (160) & 1.0000 & 1.0000 \\
D - full & General (160) & 0.9937 & 0.9938 \\
\emph{(cf.)} VTCF & General (160) & 0.9875 & 0.9875 \\
Text-Only & Hard (33) & 0.0000 & - \\
A / C / D (tied) & Hard (25) & 0.6305 & - \\
\emph{(cf.)} Full VTCF & Hard (29) & \textbf{1.0000} & - \\
\bottomrule
\end{tabular}
\end{table}
Visual features alone are already highly discriminative on the general split (Table~\ref{tab:vtcf-main}), and adding title information on top does not measurably move the needle there. Full VTCF outperforms the text-only baseline by a statistically significant amount (McNemar's $\chi^2$~\cite{mcnemar1947note}, $p\!\approx\!0$), whereas the difference between full VTCF and the vision-only ablation is not significant ($p{=}1.0$) on this dataset, meaning the title is not contributing much. In the case of the hard subset, incorporating the video's own temporal visual signal leads to a correction in all 29 evaluable cases (29/29) where a confident text-only prediction was incorrect. The number 29 was not achieved on our first attempt; initially, our lookup logic only considered the held-out test split and identified 4 usable comparisons, until modified to search across all splits for each hard-case video ID (Section~\ref{sec:verification}).
\paragraph{TDS distribution (diagnostic, pre-training).} In opposition to the bait-and-switch hypothesis, we observe that clickbait videos have \emph{lower} hook-to-delivery divergence (mean TDS 0.383)  than genuine videos (0.644; Mann-Whitney $U$~\cite{mann1947test}, $p\!\approx\!0$). We read this as static, low-effort clickbait production versus genuine videos' greater scene variety (interview, B-roll, studio) across a real, evolving timeline. We motivated the use of TDS directly as a contrastive training signal (Eq.~\ref{eq:tds-loss}), not as a post-hoc diagnostic.
\subsection{SemanticVTCF: general test set and hard subset}
\vspace*{-0.2em}
The two regimes are cleanly separated in Table~\ref{tab:vtcf-main}. On the general split, only one video's prediction ever changes over all four ablations, and the near-ceiling scores come from title saturation (Section~\ref{sec:verification}), not from OCR or the summary adding real capability. The hard subset is where the two axes actually separate: the visual signal rescues \textbf{100\%} of high-confidence text failures, while the semantic signal rescues only \textbf{64\%}, and OCR plus the summary add no correction beyond the title alone (ablations A, C, and D make identical predictions). We treat the hard subset, not the general split, as the primary evidence for how much the semantic axis actually contributes in practice.
\subsection{Thumbnail OCR channel}
\label{sec:ocr}
\vspace*{-0.2em}

\begin{table}[t]
\centering
\footnotesize
\caption{OCR yield before and after the thumbnail fix.}
\label{tab:ocr}
\begin{tabular}{@{}lrr@{}}
\toprule
\textbf{Category} (of 1600) & \textbf{Before} & \textbf{After} \\
\midrule
Empty (no text) & 877 & 889 \\
Unusable/garbage & 586 & 101 \\
Usable Bangla text & 137 (8.6\%) & \textbf{610 (38.1\%)} \\
\bottomrule
\end{tabular}
\end{table}

Our initial extraction pulled text from a scene-detected frame (chosen for visual salience, not legibility) with no confidence filtering. Switching to the actual thumbnail and filtering at $\geq$0.4 confidence raised usable-text yield by \textbf{4.4$\times$} (Table~\ref{tab:ocr}); we picked this cutoff by hand-inspecting outputs across thresholds — below it, strings were mostly garbled noise, above it, correct-but-low-contrast captions were being discarded for no precision gain. Even so, OCR adds no measurable benefit beyond title+summary in either evaluation (Table~\ref{tab:vtcf-main}) — a genuine negative result, not an extraction-limited one.

\vspace*{-0.6 em}
\section{Verification}
\label{sec:verification}
\vspace*{-0.5em}

Some headline numbers here (F1\,=\,1.0000 on several ablations and on the VTCF hard subset) are high enough that we didn't want to just report them without checking. So we ran three checks, plus a tabulated audit of the engineering issues we ran into along the way.

\paragraph{Leakage screening.} No video-ID overlap turned up in any train/val/test intersection, for either finding. We did catch one issue though: the SemanticVTCF split silently changed composition on every re-run, since the corpus grew incrementally and the split was never saved to disk. Not leakage, but an irreproducibility risk; fixed by persisting the split to a fixed file once created.

\paragraph{Title-only isolation control.} A title-only variant (ablation A), same architecture, scored F1\,=\,0.9937 - statistically indistinguishable from the full model (0.9937--1.0000); only 1 of 160 test predictions ever changed across all four ablations. So the general split is essentially saturated by the title alone, which is why we lean on the hard subset as our real evidence.

\begin{figure*}[t]
\centering

\includegraphics[width=0.7\textwidth, height=0.25\textwidth]{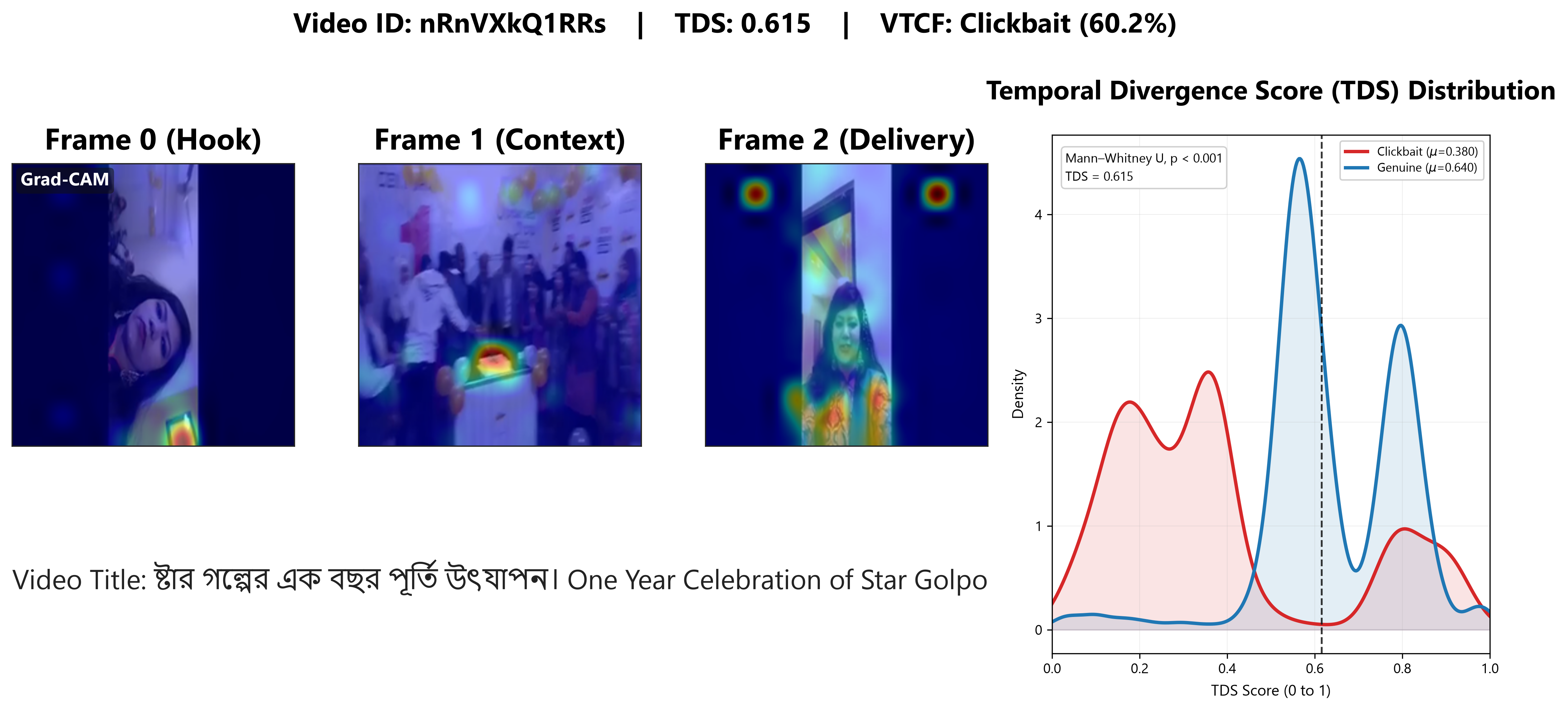}
\caption{Video \texttt{nRnVXkQ1RRs} (office-anniversary): Grad-CAM on hook/context/delivery
  frames and TDS distribution (TDS\,=\,0.615).}
\label{fig:engineering-example}
\end{figure*}

\paragraph{Manual reading.} We read title, OCR text, and generated summary side by side for 10 videos, and the summaries hold up as genuine descriptions rather than reworded titles. One case, fig.~\ref{fig:engineering-example}, (\texttt{ID-nRnVXkQ1RRs}, an office-anniversary video) even shows the summary correctly overriding a title that sounds alarming but is actually celebratory.
\begin{table}[t]
\centering
\footnotesize
\caption{Engineering issues and fixes.}
\label{tab:problems}
\begin{tabular}{@{}p{2.1cm}p{2.6cm}p{2.2cm}@{}}
\toprule
\textbf{Problem} & \textbf{Diagnosis / fix} & \textbf{Outcome} \\
\midrule
ASR output wrong language & Benchmarked 3 ASR models on 50-video pilot; switched to Bengali-tuned Whisper & 50/50 pilot videos readable \\
Text-only baseline silently used image pipeline & Traced code path; built genuinely isolated text-only path; retrained & F1 corrected 0.34$\rightarrow$0.9851 \\
Hard-subset eval only found 4/33 & Search logic expanded from test-split-only to all splits & Coverage raised to 29/33 \\
Split drift (unpersisted) & Persisted exact split assignment to a fixed file & Splits reproducible run-to-run \\
OCR mostly garbage (8.6\% usable) & Diagnosed wrong source image; switched to true thumbnail + confidence filter & 38.1\% usable (4.4$\times$) \\
Checkpoint state-dict load failure (library version change) & Wrote key-remapping compatibility utility & Checkpoint restored, no retraining needed \\
\bottomrule
\end{tabular}
\end{table}
Table~\ref{tab:problems} lists six such issues for transparency; each one was caught \emph{before} being reported as a final number, not after the fact. None of them affect the post-fix, verified numbers reported in Section~\ref{sec:results}.

\vspace*{-0.6 em}
\section{Analysis: Semantic Signal}
\label{sec:analysis}
\vspace*{-0.5em}

Study manually examined the 9 videos that both SemanticVTCF and the text-only baseline get wrong, all of which VTCF classifies correctly. A closer look reveals two distinct failure modes that share a single structural cause, summarized in Table~\ref{tab:failures}.
\begin{table}[t]
\centering
\footnotesize
\caption{Two shared failure patterns.}
\label{tab:failures}
\begin{tabular}{@{}p{1.7cm}p{4.6cm}c@{}}
\toprule
\textbf{Pattern} & \textbf{Mechanism} & \textbf{Count} \\
\midrule
False clickbait & Sensational title + calm, factual report; Gemini summary reads as neutral wire-copy, flagging a mismatch that is not real deception & 4/9 \\
False non-clickbait & Aggressive visual manipulation (banners, dramatic B-roll, ad overlays) + flat neutral voiceover; summary reads clean, missing the visual deception entirely & 5/9 \\
\bottomrule
\end{tabular}
\end{table}

In Type 1 (\emph{False Clickbait}, 4/9 cases), real news channels report actual events objectively but add sensational headlines for clicks. Once Gemini summarizes the ASR transcript, the result reads as a neutral, professional broadcast. So, the semantic model sees a mismatch against the sensational title and wrongly flags a completely standard report.

In Type 2 (\emph{False Non-Clickbait}, 5/9 cases), content farms create deceptive videos around flashing death-count chyrons and dramatic B-roll while keeping the narration flat to avoid moderation. Because the Gemini summariser only has the transcript to work from, it strips away all that visual packaging and produces a summary. The title and the summary appear to be aligned and factual, so the semantic model completely misses the deception.

VTCF finds all 9 cases because the visual-temporal modelling directly finds the production format itself: static B-roll repetition, lower-third overlays, channel branding. Since this evidence lives on screen, not in speech, this is a \textbf{structural ceiling} for speech-only summarization, not something better prompting or ASR could fix.

\vspace*{-0.6 em}
\section*{Limitations}
\label{sec:limitations}
\vspace*{-0.5em}
SemanticVTCF uses less data than VTCF (a 20\% stratified subset 1,591 compared to the full 8,047 video corpus) which should be considered along with the accuracy numbers. The hard subset is also small, testable on 29 out of 33 videos for VTCF and 25 out of 33 for SemanticVTCF. The 100\% versus 64\% pattern stayed consistent across two independent manual audits. On the test set, SemanticVTCF's ablation differences are based on just one wrong prediction out of 160 (Section~\ref{sec:verification}) and are not strong on their own. We see the subset as the main evidence and the general split as just a way to check title saturation. The semantic signal also relies on Gemini's fixed output style a different summarizer might keep more production-related clues, but our structural explanation (Section~\ref{sec:analysis}) shows this would not close the full 36-point difference alone. Finally, about credit: Eq.~\ref{eq:tds-loss}--\ref{eq:sds} use an existing contrastive loss family, from Broscoțeanu and Ionescu \cite{broscoteanu-ionescu-2023-rociclo}; our work is the adaptation and the TDS/SDS creation, not the contrastive margin method itself.

\vspace*{-1 em}
\section{Conclusion}
\vspace*{-0.5em}

This paper presents a comparison of architectures for detecting visual temporal and speech semantic contradictions in Bangla clickbait. The difference is clear: in the hard cases, the visual timeline outperforms the LLM-summarized transcript by a large margin (\textbf{100\%} rescue vs.\ \textbf{64\%}. Text summarization does not capture the production-style evidence that visual modeling directly observes. So better prompting alone cannot fix this gap. We also found a result that was verified twice and seems counterintuitive: authentic videos show \emph{greater} promise delivery divergence than clickbait in both metrics and modalities. Since VTCF and SemanticVTCF use the fusion template and differ only in the delivery side this result shows the promise delivery framing itself, not either architecture. This result should apply to low-resource platforms where a claim can be checked against a videos visual or spoken record. Two directions follow: denser or learned frame sampling beyond our three keyframes~\cite{tran2015learning}, and feeding summarization the production cues, on-screen text, shot structure, editing cadence, that a linguistic pipeline leaves out by design.

\vspace*{-2em}
\begin{small}

\end{small}
\end{document}